\documentclass[conference]{IEEEtran}
\IEEEoverridecommandlockouts

\usepackage{cite}
\usepackage{amsmath,amssymb,amsfonts,amsthm}
\usepackage{algorithmic}
\usepackage{graphicx}
\usepackage{textcomp}
\usepackage{xcolor}
\usepackage{microtype}
\usepackage{booktabs}
\usepackage{hyperref}
\usepackage{mathtools}
\usepackage{bm}
\usepackage{siunitx}
\usepackage[capitalize,noabbrev]{cleveref}
\usepackage{tikz}
\usepackage{pgfplots}
\usepackage{subcaption}
\usetikzlibrary{patterns}
\pgfplotsset{compat=1.18}

\newtheorem{Proposition}{Proposition}
\theoremstyle{plain}

\theoremstyle{definition}

\theoremstyle{remark}

\newtheorem*{problemstatement}{Problem Statement}

\newcommand{\saug}{\tilde{s}}

\begin{document}

\title{Multimodal Context Understanding for Safe and Adaptive Autonomous Decision-Making%
\thanks{Code and experiments:
\url{https://github.com/payamkhansalamati/RLSWAN}}}
\author{
\IEEEauthorblockN{Ali Salamati}
\IEEEauthorblockA{
LMU Munich\\
Email: salamati@tum.de
}
\and
\IEEEauthorblockN{Swantje Plambeck}
\IEEEauthorblockA{
Hamburg University of Technology\\
Email: swantje.plambeck@tuhh.de
}
}

\maketitle

\begin{abstract}
We propose a multimodal context-aware extension of proximal policy optimization (PPO) for autonomous systems operating under uncertainty. The framework augments the state representation by integrating physical variables with inferred human cognitive-affective context from multimodal signals, enabling adaptive, context-sensitive decision-making. By embedding risk sensitivity directly into the policy and value functions, the method enables uncertainty-aware optimization of safety, comfort, and efficiency via context-conditioned reward shaping. An advantage function over the augmented state space ensures stable policy improvement under context-dependent dynamics.

We evaluate the approach in a longitudinal autonomous driving car-following scenario with varying traffic conditions and latent human states. Compared to PID, vanilla PPO, and a hybrid risk-governed controller, the proposed method achieves improved safety and robustness under dynamic conditions, while maintaining the comfort and stability of policy-gradient methods. The results demonstrate the value of multimodal context integration for safe, adaptive autonomous decision-making.
\end{abstract}


\section{Introduction}

Autonomous systems must continuously balance safety, efficiency, and stability while operating in dynamic, uncertain, and interactive environments. This challenge becomes particularly pronounced when decision-making depends not only on observable physical states but also on latent contextual factors, including environmental complexity, task structure, and human-related influences. Recent advances in robotics emphasize the importance of learning under uncertainty and partial observability, where robust behavior requires integrating perception, representation, and control \cite{pappas2017control, schoellig2019learning}.

Conventional reinforcement learning (RL) approaches typically optimize policies based solely on observable state variables, which can yield strong nominal performance but often lack robustness under distributional shifts. In contrast, recent work highlights the need for uncertainty-aware and safety-critical learning frameworks, where policies explicitly account for model uncertainty, safety constraints, and risk-sensitive objectives \cite{pappas2017control, schoellig2019learning, garcia2015safeRL}. These challenges are especially critical in human-centered autonomy, where system behavior must adapt to non-stationary objectives and multimodal interaction signals.

A key limitation of existing approaches is the insufficient incorporation of multimodal contextual information into decision-making. Autonomous driving and robotic systems operate in environments where optimal behavior depends not only on physical variables but also on latent human states such as intent, stress, fatigue, and interaction history. Prior work has demonstrated that multimodal perception and representation learning can significantly enhance environment understanding and decision quality \cite{schmid2021selfsupervised, hausman2018learning, meteier2023dataset, xiang2024multimodal}. These findings suggest that context is not peripheral but fundamental to robust autonomous behavior.

In this setting, context serves as a semantic abstraction layer that disambiguates multimodal observations and enables adaptive control under uncertainty. For example, identical physiological signals may correspond to different cognitive states depending on environmental conditions, requiring context-conditioned interpretation and response. Recent advances in multimodal learning and uncertainty-aware control further support integrating context into the perception--decision pipeline \cite{hausman2018learning, schoellig2019learning, empatheticcar2021}.

Motivated by these developments, we propose a context-aware policy optimization framework that integrates multimodal contextual information directly into reinforcement learning. Specifically, we augment the physical state with a compact context representation inferred from physiological proxies and optimize a risk-sensitive policy-gradient objective over this augmented state. This formulation enables uncertainty-aware, context-conditioned decision-making, allowing the agent to adapt safety, comfort, and efficiency trade-offs dynamically.

We evaluate the proposed approach in a longitudinal autonomous driving scenario and compare it against classical and learning-based baselines, including PID control, vanilla PPO, and a hybrid risk-governed controller. The results demonstrate that incorporating multimodal context into policy optimization improves safety and robustness while preserving the stability and efficiency of policy-gradient methods.

\section{Preliminaries and Problem Statement}
In this section, we discuss the Trust Region approach as a reinforcement learning technique, its limitations, and an extension based on clipped objective functions to address these drawbacks. We then introduce our problem formulation.

\subsection{Trust Region Policy Optimization (TRPO)}
The goal of reinforcement learning is to find an optimal policy $\pi$---a strategy
that maps states to actions in a way that maximizes the total cumulative
reward over time. In this context, the policy acts as the agent’s
decision-making core, guiding its behavior to solve the task by
consistently selecting the most valuable actions in any given situation. The authors in \cite{schulman2015trpo} propose maximizing a surrogate objective subject to a constraint on the Kullback--Leibler (KL) divergence between the old and updated policy distributions, as follows:
\begin{align}
\underset{\theta}{\text{maximize}} \quad
& \hat{\mathbb{E}}_t \left[
\frac{\pi_\theta(a_t \mid s_t)}{\pi_{\theta_{\mathrm{old}}}(a_t \mid s_t)}
\hat{A}_t
\right] \\
\text{subject to} \quad
& \hat{\mathbb{E}}_t \!\left[
\mathrm{KL}\!\left[
\pi_{\theta_{\mathrm{old}}}(\cdot \mid s_t),
\pi_\theta(\cdot \mid s_t)
\right]
\right] \le \delta,
\end{align}
where $\theta_{\mathrm{old}}$ denotes the vector of policy parameters prior to the update. The parameter $\pi_\theta$ denotes a stochastic policy and $\hat{A}_t$ represents an estimator of the advantage function at time step $t$. The expectation $\hat{\mathbb{E}}_t[\cdot]$ denotes the empirical average computed over a finite batch of sampled data.

The theory underlying TRPO suggests using a penalty term instead of a constraint; that is, solving the following unconstrained optimization problem:
\begin{equation}
\begin{aligned}
\underset{\theta}{\text{maximize}} \quad
\hat{\mathbb{E}}_t \Bigg[
&\frac{\pi_\theta(a_t \mid s_t)}{\pi_{\theta_{\mathrm{old}}}(a_t \mid s_t)}
\hat{A}_t \\
&- \beta \,
\mathrm{KL}\!\left(
\pi_{\theta_{\mathrm{old}}}(\cdot \mid s_t),
\pi_\theta(\cdot \mid s_t)
\right)
\Bigg]
\end{aligned}
\end{equation}

TRPO is computationally expensive because it enforces a hard KL-divergence constraint using second-order optimization methods. Replacing this constraint with a penalty term introduces the parameter $\beta$, which simplifies the optimization to a first-order method. However, selecting an appropriate value for $\beta$ is difficult and can lead to instability, as no fixed value works well across all training stages.

The authors in \cite{schulman2017ppo} avoid the complexity of TRPO by completely removing the hard KL constraint and instead modifying the objective function. They introduces a clipped surrogate objective, which limits how much the policy can change by clipping the probability ratio within a small range. This allows the use of simple first-order optimization (e.g., SGD) while still preventing overly large policy updates.

\subsection{Problem Statement}
We formulate the following problem statement

\begin{problemstatement}[Context-Aware Policy Optimization under Uncertainty]
Consider a stochastic dynamical system under partial observability:
\[
s_{t+1} = f(s_t, a_t, w_t), \quad a_t \sim \pi_\theta(\cdot \mid \tilde{s}_t),
\]
where $w_t$ denotes process noise. Let observations be given by
\[
o_t = h(s_t, \xi_t),
\]
with observation noise $\xi_t$, and let a context inference function
\[
c_t = \phi(o_{0:t})
\]
map multimodal observation histories to a latent context representation. Define the augmented state $\tilde{s}_t = [s_t, c_t]$.

Given a temporal specification $\Psi$, let $\mathbb{P}_w(\mathcal{S} \models \Psi)$ denote the satisfaction probability. Let $\pi_\theta(s_t)$ and $\pi_\theta(\tilde{s}_t)$ denote policies defined on the physical and augmented state spaces, inducing systems $\mathcal{S}$ and $\mathcal{S}^{\mathrm{aug}}$, respectively.

Determine whether incorporating multimodal context improves satisfaction under uncertainty, i.e.,
\[
\mathbb{P}_w(\mathcal{S}^{\mathrm{aug}} \models \Psi) \geq \mathbb{P}_w(\mathcal{S} \models \Psi).
\]
\end{problemstatement}

\section{Context-Aware Policy Optimization}
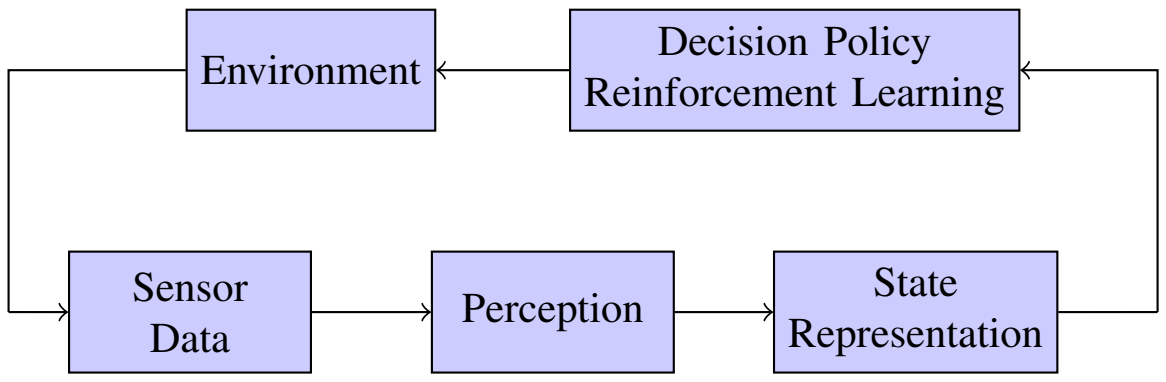
\begin{figure}[ht]
  \centering
  \begin{tikzpicture}[scale = 0.8, transform shape]
    \tikzstyle{style1} = [draw,fill=blue!20,minimum width=2cm,minimum height = 1cm,align=center];
    \node[style1] at (0,0) (env) {Environment};
    \node[style1] at ( 4, 0) (dec) {Decision Policy \\ Reinforcement Learning};
    \node[style1] at (5,-2) (state) {State \\ Representation};
    \node[style1] at (2,-2) (perceive) {Perception};
    \node[style1] at (-1,-2) (sense) {Sensor \\ Data};

    \draw[<-] (env) -- (dec);
    \draw[<-] (dec) -| (7,-2);
    \draw (7,-2) -- (state);
    \draw[<-] (state) -- (perceive);
    \draw[<-] (perceive) -- (sense);
    \draw[<-] (sense) -- (-2.5,-2);
    \draw (-2.5, -2) |- (env);
\end{tikzpicture}
  \caption{Overview of the proposed framework}
  \label{fig:concept}
\end{figure}

In this section, we introduce a context-aware extension of policy optimization that incorporates both physical state information and inferred contextual signals. Building on the framework illustrated in Figure~\ref{fig:concept}, we formalize how contextual information is integrated into the policy and value functions. This leads to a modified PPO objective that enables stable and efficient learning under context-dependent dynamics.

As illustrated in Figure~\ref{fig:concept}, the overall framework consists of an interaction loop between the environment and the agent, where observations are first processed through a generative model (e.g., an LLM with memory) to extract structured representations. These representations are then passed to a task-specific module that performs reasoning or decomposition to guide decision-making. The selected actions are executed in the environment, and the resulting feedback is used to update the system, enabling continuous learning and adaptation.

The following proposition formalizes the context-aware extension of the PPO objective by incorporating the augmented state representation into both the policy ratio and the advantage function.
\begin{Proposition}[Context-Conditioned PPO]
Let the augmented state be defined as
\begin{equation}
 \saug_t = [s_t, c_t],
\end{equation}
where $c_t$ denotes a latent context variable inferred from multimodal observations.

Define the PPO probability ratio over the augmented state as
\begin{equation}
 r_t(\theta)=\frac{\pi_\theta(a_t\mid \saug_t)}{\pi_{\theta_{\mathrm{old}}}(a_t\mid \saug_t)}.
\end{equation}
The conservative surrogate objective is given by
\begin{equation}
 L^{\mathrm{CPI}}(\theta)=\hat{\mathbb{E}}_t\left[r_t(\theta)\hat{A}_t\right],
\end{equation}
and the clipped objective is defined as
\begin{equation}
L^{\mathrm{CLIP}}(\theta)=\hat{\mathbb{E}}_t\left[\min\left(r_t(\theta)\hat{A}_t,\ \mathrm{clip}(r_t(\theta),1-\epsilon,1+\epsilon)\hat{A}_t\right)\right].
\end{equation}
The advantage function over the augmented state is defined as
\begin{equation}
\hat{A}(\saug_t,a_t)=Q(\saug_t,a_t)-V(\saug_t).
\end{equation}
\end{Proposition}

This proposition ensures that both policy improvement and value estimation are conditioned on physical driving variables and the inferred human context.

\subsection{Reward Design (Example)}
Let us consider an autonomous car-following problem. We define the physical state as
\begin{equation}
 s_t = \left[d_t,\ v_t^{\mathrm{ego}},\ v_t^{\mathrm{lead}},\ a_t,\ j_t\right],
\end{equation}
where $d_t$ is the gap to the lead vehicle, $v_t^{\mathrm{ego}}$ and $v_t^{\mathrm{lead}}$ are ego and lead speeds, $a_t$ is ego acceleration, and $j_t$ is jerk.

The context state is defined as
\begin{equation}
 c_t = \left[\kappa_t^{\mathrm{stress}},\ \kappa_t^{\mathrm{fatigue}},\ h_t^{\mathrm{pref}},\ \kappa_t^{\mathrm{comfort}},\ \kappa_t^{\mathrm{eff}}\right],
\end{equation}
where stress and fatigue are normalized latent-state estimates, $h_t^{\mathrm{pref}}$ is the preferred time headway, and the final two terms encode comfort and efficiency priorities.

The reward is decomposed into safety, comfort, efficiency, and context-shaping terms:
\begin{equation}
 r_t=r_t^{\mathrm{safe}}+\kappa_t^{\mathrm{eff}}r_t^{\mathrm{eff}}+\kappa_t^{\mathrm{comfort}}r_t^{\mathrm{comfort}}+r_t^{\mathrm{context}}.
\end{equation}
where,
\begin{align}
r_t^{\mathrm{safe}} &= - w_{\mathrm{col}} \, \mathbf{1}_{\{d_t \leq 0\}}
- w_{\mathrm{gap}} \, \max\left(0, h_t^{\mathrm{safe}} - h_t \right) \\[6pt]
h_t &= \frac{d_t}{v_t^{\mathrm{ego}} + \epsilon} \\[6pt]
r_t^{\mathrm{comfort}} &= - \left( |j_t| + \alpha |a_t| \right) \\[6pt]
r_t^{\mathrm{eff}} &= - \left| v_t^{\mathrm{ego}} - v^{\mathrm{target}} \right|
\end{align}
\begin{equation}
\begin{aligned}
r_t^{\mathrm{context}} ={} & - \lambda_{\mathrm{stress}} \kappa_t^{\mathrm{stress}} |j_t|
- \lambda_{\mathrm{fatigue}} \kappa_t^{\mathrm{fatigue}} \max(0, a_t) \\
& - \lambda_{\mathrm{headway}} \left| h_t - h_t^{\mathrm{pref}} \right|
\end{aligned}
\end{equation}
The reward formulation depends on a set of physical and context-dependent variables describing the driving situation. The variable $d_t$ denotes the distance (gap) to the lead vehicle, while $v_t^{\mathrm{ego}}$ represents the velocity of the ego vehicle and $v^{\mathrm{target}}$ the desired target speed. The quantities $a_t$ and $j_t$ correspond to acceleration and jerk, capturing driving smoothness. The time headway $h_t$ is derived from the distance and velocity, with $h_t^{\mathrm{safe}}$ and $h_t^{\mathrm{pref}}$ denoting safety-critical and preferred headway values, respectively. The indicator function $\mathbf{1}_{\{d_t \leq 0\}}$ captures collision events. Contextual modulation is introduced through $\kappa_t^{\mathrm{stress}}$ and $\kappa_t^{\mathrm{fatigue}}$, which represent normalized stress and fatigue levels. Finally, scalar coefficients $w_{\mathrm{col}}, w_{\mathrm{gap}}, \alpha$, and $\lambda_{\mathrm{stress}}, \lambda_{\mathrm{fatigue}}, \lambda_{\mathrm{headway}}$ weight the relative importance of safety, comfort, efficiency, and context-dependent penalties.

\section{Case Study Setup}
The case study considers longitudinal car-following on a one-dimensional simulated highway. Each episode lasts \SI{50}{\second} with timestep $\Delta t=\SI{0.1}{\second}$. The ego vehicle aims to follow a scripted lead vehicle while balancing safety, comfort, and efficiency, subject to acceleration bounds of $[-3.0,+2.0]$~\si{\meter\per\second\squared} and a target speed of \SI{15}{\meter\per\second}.

The lead vehicle follows one of five profiles: constant speed, sinusoidal oscillation, emergency braking, stop-and-go, and stochastic AR(1)-based random-smooth perturbations. Human context is synthesized from physiological proxies including heart rate, heart-rate variability, respiration rate, and a fatigue index. These signals are mapped into four regimes: calm, stressed, fatigued, and combined stress-fatigue.

We compare four controllers: (i) a deterministic PID baseline with fixed headway, (ii) vanilla PPO trained on the physical state only, (iii) context-aware PPO trained on the augmented state, and (iv) a hybrid controller that uses context PPO as its nominal policy and a risk-governed fallback mode for high-risk conditions. All controllers are evaluated over five random seeds.

We evaluate controller behavior using four criteria: safety, comfort, performance, and stability, each defined as an aggregate of multiple normalized indicators. Safety captures the ability to avoid unsafe following situations and accounts for collision occurrence, the minimum distance to the lead vehicle, and the frequency of violating a safe headway. Comfort reflects the smoothness of the driving behavior and is evaluated through the magnitude and variability of acceleration and jerk, penalizing abrupt or aggressive maneuvers. Performance measures task effectiveness by considering both speed tracking accuracy relative to a desired target velocity and the cumulative reward achieved over an episode. Stability quantifies the consistency of the control actions over time, based on fluctuations in acceleration and variability in jerk, thereby capturing oscillatory behavior. Together, these metrics provide a comprehensive and balanced assessment of controller performance across safety, ride quality, efficiency, and robustness.

% Colors matched to the original plot
\definecolor{pidblue}{RGB}{93, 125, 184}
\definecolor{ppoOrange}{RGB}{221, 138, 91}
\definecolor{ctxGreen}{RGB}{94, 169, 108}
\definecolor{hybCyan}{RGB}{52, 179, 198}
% Shared style for all 6 bar plots
\pgfplotsset{
  metricbar/.style={
    width=\linewidth,
    height=3cm,
    ybar,
    bar width=16pt,
    bar shift=0pt,
    grid=major,
    grid style={gray!25},
    xtick={1,2,3,4},
    xticklabels={},
    xtick style={draw=none},
    xmajorgrids=false,
    y tick label style={font=\scriptsize},
    label style={font=\footnotesize},
    xmin=0.4, xmax=4.6,
    error bars/y dir=both,
    error bars/y explicit,
    error bars/error bar style={black, line width=0.8pt},
    error bars/error mark options={black, mark size=2.5pt, line width=0.8pt, rotate=90},
    enlarge y limits={upper, value=0.12},
  }
}

\begin{figure*}[t]
  \centering
  % Row 1
  \begin{subfigure}[b]{0.32\textwidth}
    \centering
    \begin{tikzpicture}
      \begin{axis}[metricbar, ylabel={Collision Rate}, ymin=-0.18, ymax=1.28]
        \addplot[fill=pidblue,   draw=none] coordinates {(1, 0.00) +- (0, 0.00)};
        \fill[pidblue] (axis cs:1,0.00) circle (2pt);
        \addplot[fill=ppoOrange, draw=none] coordinates {(2, 0.82) +- (0, 0.39)};
        \addplot[fill=ctxGreen,  draw=none] coordinates {(3, 0.48) +- (0, 0.50)};
        \addplot[fill=hybCyan,   draw=none, postaction={pattern=north east lines, pattern color=white}]
          coordinates {(4, 0.36) +- (0, 0.49)};
      \end{axis}
    \end{tikzpicture}
    \caption{Collision Rate}
    \label{fig:collision_rate}
  \end{subfigure}
  \hfill
  \begin{subfigure}[b]{0.32\textwidth}
    \centering
    \begin{tikzpicture}
      \begin{axis}[metricbar, ylabel={HW Violation \%}, ymin=-6, ymax=86]
        \addplot[fill=pidblue,   draw=none] coordinates {(1,  0.53) +- (0,  1.60)};
        \fill[pidblue] (axis cs:1,0.53) circle (2pt);
        \addplot[fill=ppoOrange, draw=none] coordinates {(2, 46.42) +- (0, 34.40)};
        \addplot[fill=ctxGreen,  draw=none] coordinates {(3, 26.64) +- (0, 21.10)};
        \addplot[fill=hybCyan,   draw=none, postaction={pattern=north east lines, pattern color=white}]
          coordinates {(4, 17.24) +- (0, 19.20)};
      \end{axis}
    \end{tikzpicture}
    \caption{HW Violation \%}
    \label{fig:hw_violation}
  \end{subfigure}
  \hfill
  \begin{subfigure}[b]{0.32\textwidth}
    \centering
    \begin{tikzpicture}
      \begin{axis}[metricbar, ylabel={Mean $|\mathrm{Jerk}|$ [m/s$^3$]}, ymin=0, ymax=1.28]
        \addplot[fill=pidblue,   draw=none] coordinates {(1, 0.69) +- (0, 0.53)};
        \addplot[fill=ppoOrange, draw=none] coordinates {(2, 0.22) +- (0, 0.15)};
        \addplot[fill=ctxGreen,  draw=none] coordinates {(3, 0.16) +- (0, 0.07)};
        \addplot[fill=hybCyan,   draw=none, postaction={pattern=north east lines, pattern color=white}]
          coordinates {(4, 0.14) +- (0, 0.06)};
      \end{axis}
    \end{tikzpicture}
    \caption{Mean $|\mathrm{Jerk}|$ [m/s$^3$]}
    \label{fig:mean_jerk}
  \end{subfigure}
  \par\vspace{1em}

  % Row 2
  \begin{subfigure}[b]{0.32\textwidth}
    \centering
    \begin{tikzpicture}
      \begin{axis}[metricbar, ylabel={Speed Error [m/s]}, ymin=0, ymax=11.5]
        \addplot[fill=pidblue,   draw=none] coordinates {(1, 3.14) +- (0, 1.85)};
        \addplot[fill=ppoOrange, draw=none] coordinates {(2, 2.98) +- (0, 1.38)};
        \addplot[fill=ctxGreen,  draw=none] coordinates {(3, 6.41) +- (0, 4.50)};
        \addplot[fill=hybCyan,   draw=none, postaction={pattern=north east lines, pattern color=white}]
          coordinates {(4, 6.57) +- (0, 3.92)};
      \end{axis}
    \end{tikzpicture}
    \caption{Speed Error [m/s]}
    \label{fig:speed_error}
  \end{subfigure}
  \hfill
  \begin{subfigure}[b]{0.32\textwidth}
    \centering
    \begin{tikzpicture}
      \begin{axis}[
        metricbar,
        ylabel={Episode Return},
        ymin=-2300,
        ymax=200
      ]
        \addplot[fill=pidblue,   draw=none] coordinates {(1,  -794.32) +- (0, 420.00)};
        \addplot[fill=ppoOrange, draw=none] coordinates {(2,  -576.59) +- (0, 235.00)};
        \addplot[fill=ctxGreen,  draw=none] coordinates {(3, -1314.24) +- (0, 825.00)};
        \addplot[fill=hybCyan,   draw=none, postaction={pattern=north east lines, pattern color=white}]
          coordinates {(4, -1257.65) +- (0, 705.00)};
      \end{axis}
    \end{tikzpicture}
    \caption{Episode Return}
    \label{fig:episode_return}
  \end{subfigure}
  \hfill
  \begin{subfigure}[b]{0.32\textwidth}
    \centering
    \begin{tikzpicture}
      \begin{axis}[metricbar, ylabel={Min Gap [m]}, ymin=-8, ymax=28]
        \addplot[fill=pidblue,   draw=none] coordinates {(1, 16.59) +- (0, 6.00)};
        \addplot[fill=ppoOrange, draw=none] coordinates {(2,  2.93) +- (0, 7.40)};
        \addplot[fill=ctxGreen,  draw=none] coordinates {(3,  2.59) +- (0, 5.30)};
        \addplot[fill=hybCyan,   draw=none, postaction={pattern=north east lines, pattern color=white}]
          coordinates {(4,  5.64) +- (0, 7.40)};
      \end{axis}
    \end{tikzpicture}
    \caption{Min Gap [m]}
    \label{fig:min_gap}
  \end{subfigure}
  \par\vspace{1em}

  % Shared controller legend
  \begin{subfigure}[b]{0.96\textwidth}
    \centering
    \begin{tabular}{@{}c l@{\hspace{1em}}c l@{}@{\hspace{1em}}c l@{\hspace{1em}}c l@{}}
      \tikz\fill[pidblue] (0,0) rectangle (0.3,0.14); & PID Baseline &
      \tikz\fill[ppoOrange] (0,0) rectangle (0.3,0.14); & Vanilla PPO &
      \tikz\fill[ctxGreen] (0,0) rectangle (0.3,0.14); & Context-Aware PPO &
      \tikz\fill[hybCyan] (0,0) rectangle (0.3,0.14); & Hybrid Context+PID
    \end{tabular}
    \caption{Legend}
    \label{fig:controller_legend}
  \end{subfigure}

  \caption{Aggregate Metrics Comparison (mean $\pm$ std). Detailed comparison of controller performance across individual metrics.}
  \label{fig:aggregate_metrics}
\end{figure*}
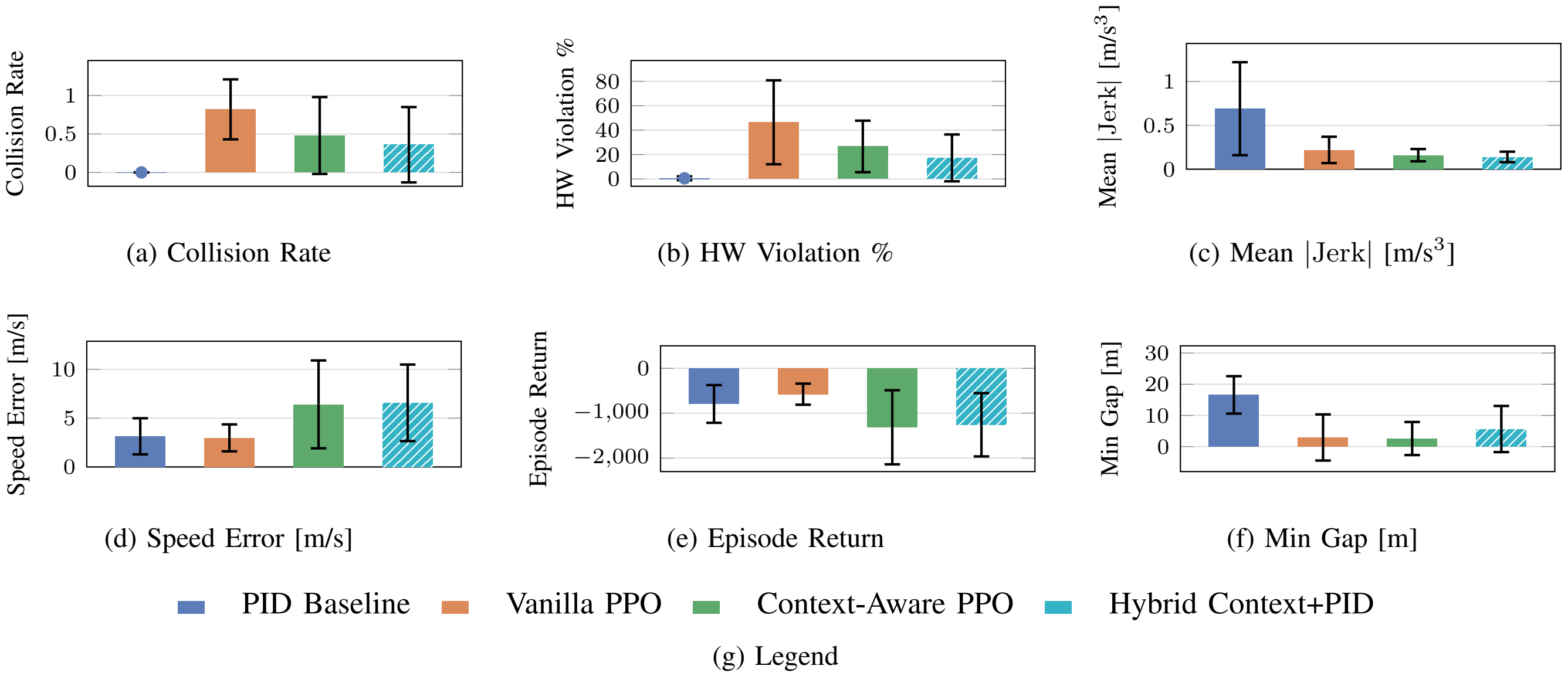

\begin{figure}[ht]
\centering
% Colors matched to the original plot
\definecolor{pidblue}{RGB}{93, 125, 184}
\definecolor{ppoOrange}{RGB}{221, 138, 91}
\definecolor{ctxGreen}{RGB}{94, 169, 108}
\definecolor{hybCyan}{RGB}{52, 179, 198}
\definecolor{bggray}{RGB}{246, 246, 246}

\begin{tikzpicture}[scale=2]

  % Concentric grid circles
  \foreach \r/\label in {0.2/0.2, 0.4/0.4, 0.6/0.6, 0.8/0.8} {
    \draw[gray!40, thin] (0,0) circle (\r);
    \node[font=\footnotesize, inner sep=1pt] at (145:\r+0.05) {\label};
  }
  \draw[black, thick] (0,0) circle (1.0);
  \node[font=\footnotesize, inner sep=1pt] at (145:1.15) {1.0};

  % Radial axes
  \draw[gray!40, thin] (0,0) -- (0:1.0);
  \draw[gray!40, thin] (0,0) -- (90:1.0);
  \draw[gray!40, thin] (0,0) -- (180:1.0);
  \draw[gray!40, thin] (0,0) -- (270:1.0);

  % Axis labels
  \node[right] at (0:1.03) {Safety};
  \node[above] at (90:1.03) {Comfort};
  \node[left] at (180:1.03) {Performance};
  \node[below] at (270:1.03) {Stability};
  
  % ---- Data Polygons (Table I values) ----
  % Angles: Safety=0, Comfort=90, Performance=180, Stability=270

  % PID Baseline: (0.941, 0.799, 0.343, 0.841)
  \filldraw[fill=pidblue, fill opacity=0.12, draw=pidblue, line width=1.6pt]
    (0:0.941) -- (90:0.799) -- (180:0.343) -- (270:0.841) -- cycle;

  % Vanilla PPO: (0.288, 0.908, 0.351, 0.990)
  \filldraw[fill=ppoOrange, fill opacity=0.12, draw=ppoOrange, line width=1.6pt]
    (0:0.288) -- (90:0.908) -- (180:0.351) -- (270:0.990) -- cycle;

  % Context-Aware PPO: (0.461, 0.912, 0.179, 0.972)
  \filldraw[fill=ctxGreen, fill opacity=0.12, draw=ctxGreen, line width=1.6pt]
    (0:0.461) -- (90:0.912) -- (180:0.179) -- (270:0.972) -- cycle;

  % Hybrid Context+PID: (0.582, 0.919, 0.171, 0.974)
  \filldraw[fill=hybCyan, fill opacity=0.12, draw=hybCyan, line width=1.6pt, dashed]
    (0:0.582) -- (90:0.919) -- (180:0.171) -- (270:0.974) -- cycle;

  % Data point markers
  \foreach \ang/\val in {0/0.941, 90/0.799, 180/0.343, 270/0.841}
    \fill[pidblue] (\ang:\val) circle (0.025);
  \foreach \ang/\val in {0/0.288, 90/0.908, 180/0.351, 270/0.990}
    \fill[ppoOrange] (\ang:\val) circle (0.025);
  \foreach \ang/\val in {0/0.461, 90/0.912, 180/0.179, 270/0.972}
    \fill[ctxGreen] (\ang:\val) circle (0.025);
  \foreach \ang/\val in {0/0.582, 90/0.919, 180/0.171, 270/0.974}
    \fill[hybCyan] (\ang:\val) circle (0.025);

  % Legend
  \node[anchor=north,
        inner sep=4pt, font=\footnotesize] at (0, -1.3) {
    \begin{tabular}{clcl}
      \tikz\draw[pidblue, line width=1.4pt] (0,0) -- (0.35,0) node[midway,circle,fill=pidblue,inner sep=1.5pt]{}; & PID Baseline &
      \tikz\draw[ppoOrange, line width=1.4pt] (0,0) -- (0.35,0) node[midway,circle,fill=ppoOrange,inner sep=1.5pt]{}; & Vanilla PPO \\
      \tikz\draw[ctxGreen, line width=1.4pt] (0,0) -- (0.35,0) node[midway,circle,fill=ctxGreen,inner sep=1.5pt]{}; & Context-Aware PPO  &
      \tikz\draw[hybCyan, line width=1.4pt, dashed] (0,0) -- (0.35,0) node[midway,circle,fill=hybCyan,inner sep=1.5pt]{}; & Hybrid Context+PID
    \end{tabular}
  };

\end{tikzpicture}
\caption{Normalized performance comparison across safety, comfort,
performance, and stability (higher is better). Context-aware PPO
improves safety relative to vanilla PPO while maintaining high
comfort and stability. The hybrid controller achieves the most balanced
performance, highlighting the benefit of combining context-aware
learning with explicit safety mechanisms under uncertainty.}
\end{figure}
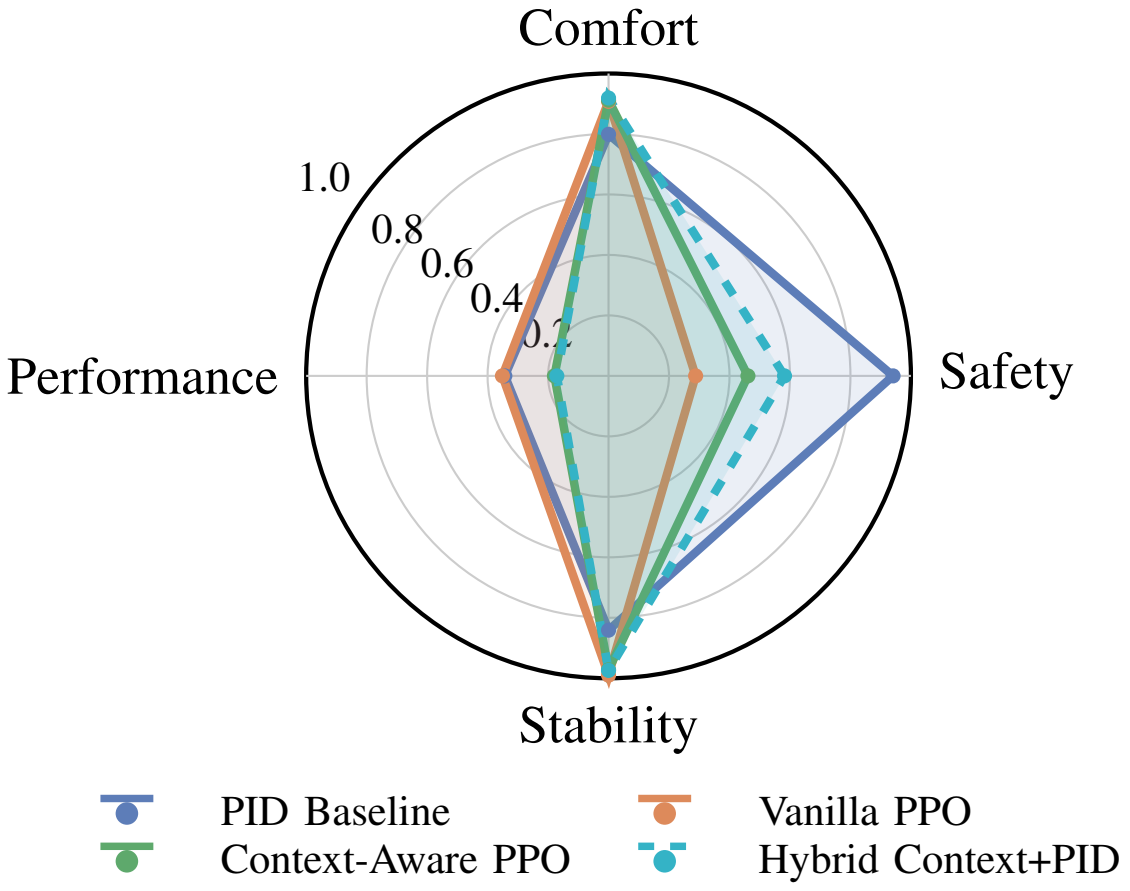

\section{Results}
\subsection{Aggregate Performance under Context and Uncertainty}

Table~\ref{tab:controller_comparison} reports normalized scores for safety, comfort, performance, and stability. The PID controller achieves the highest safety due to its conservative fixed-headway policy, but performs worse in comfort and stability. Vanilla PPO attains strong comfort and stability but exhibits the lowest safety, reflecting the limitations of context-free learning under uncertainty.

Incorporating multimodal context, context-aware PPO improves safety while preserving the advantages of policy-gradient methods. The hybrid controller achieves the most balanced performance, further increasing safety while maintaining high comfort and stability. These results highlight the benefit of combining context-aware learning with explicit safety mechanisms for robust and adaptive autonomous control.

\begin{table}[t]
\centering
\caption{Comparison of controller performance across safety, comfort, performance, and stability (higher is better). Incorporating multimodal context improves safety and robustness over vanilla PPO, while hybrid control provides the best overall trade-off under uncertainty.}
\label{tab:controller_comparison}
\resizebox{0.9\linewidth}{!}{
\begin{tabular}{lcccc}
\toprule
\textbf{Characteristic} & \textbf{PID} & \textbf{Vanilla PPO} & \textbf{Context PPO} & \textbf{Hybrid} \\
\midrule
Safety       & 0.941 & 0.288 & 0.461 & 0.582 \\
Comfort      & 0.799 & 0.908 & 0.912 & 0.919 \\
Performance  & 0.343 & 0.351 & 0.179 & 0.171 \\
Stability    & 0.841 & 0.990 & 0.972 & 0.974 \\
\bottomrule
\end{tabular}
}
\end{table}

\subsection{Interpretation}
The results reveal a fundamental trade-off between safety conservatism and adaptive performance under uncertainty. The PID controller achieves the highest safety due to its fixed-gap policy, but lacks flexibility and efficiency. In contrast, vanilla PPO demonstrates that learning-based control can achieve strong comfort and stability, yet suffers from reduced safety when contextual information is absent.
Incorporating multimodal context (e.g., stress and fatigue) enables the policy to adapt behavior under varying conditions, leading to improved safety while preserving the advantages of policy-gradient methods. This highlights the role of context-aware, uncertainty-informed decision-making in autonomous control. The hybrid controller achieves the most balanced performance, indicating that combining context-aware learning with explicit safety mechanisms provides a robust and practical approach for safety-critical autonomous systems.

\section{Discussion}
These results support the view that explicit multimodal context conditioning enhances autonomous decision-making under uncertainty. Although the context representation in this study is synthetic and low-dimensional, it produces measurable improvements in behavior, indicating that even approximate latent human-state information can improve policy adaptation in safety-critical settings.
At the same time, the findings highlight inherent trade-offs between adaptability and conservatism. Pure RL-based policies, while effective in optimizing comfort and stability, may not consistently match the safety guarantees of classical controllers. In particular, the PID baseline achieves the highest raw safety score. This underscores the value of hybrid architectures, which combine learning-based adaptability with rule-based safeguards, enabling robust performance across varying conditions.
Overall, the results emphasize the importance of integrating context, uncertainty-awareness, and safety mechanisms for reliable autonomous systems

\section{Conclusion}
We presented a multimodal context-aware policy optimization framework based on proximal policy optimization, where learning is performed over an augmented state that integrates physical driving variables with inferred human cognitive-affective context from multimodal observations. This formulation enables risk-sensitive and uncertainty-aware decision-making, allowing the agent to adapt safety, comfort, and efficiency trade-offs under varying conditions.
Empirical evaluation in a longitudinal car-following scenario shows that the proposed approach improves safety over vanilla PPO while preserving the comfort and stability of policy-gradient methods. Moreover, combining the learned policy with a risk-governed fallback mechanism yields a robust and well-balanced control strategy.
These results highlight the importance of multimodal context integration for safe and adaptive autonomous systems, bridging perception and decision-making. Future work will focus on real-world multimodal context estimation and the integration of formal safety guarantees for uncertainty-aware policy learning in safety-critical applications.

\bibliographystyle{IEEEtran}
\bibliography{bibliography}

\end{document}